\documentclass[letterpaper]{article}
\usepackage[ccby]{aaai2027}
\usepackage[hyphens]{url}
\usepackage{graphicx}
\usepackage{natbib}
\usepackage{caption}
\usepackage{booktabs}
\usepackage{multirow}
\usepackage{array}
\usepackage{amsmath,amssymb}
\newcommand{\ours}{\textsc{TrustLoco}}
\newcommand{\scorepair}[2]{\ensuremath{#1\,/\,#2}}

\title{TrustLoco: Robust Quadrupedal Parkour via \\ Trust-Aware Vision-Proprioception Fusion}
\author{
    Shengqian Chen\textsuperscript{\rm 1,\rm 2}\equalcontrib\thanks{Project leader.},
    Zijie Zhao\textsuperscript{\rm 2,\rm 1}\equalcontrib,
    Jifan Liu\textsuperscript{\rm 3}\equalcontrib,
    Xiaoxu Wang\textsuperscript{\rm 4},\\
    En Wang\textsuperscript{\rm 2,\rm 1},
    Zhonghong Ye\textsuperscript{\rm 1,\rm 2},
    Yuanheng Zhu\textsuperscript{\rm 1,\rm 2}\corresponding,
    Dongbin Zhao\textsuperscript{\rm 1,\rm 2}\corresponding,\\
    Guoxiong Wu\textsuperscript{\rm 3},
    Chenfei Wang\textsuperscript{\rm 3},
    Yifei Zhan\textsuperscript{\rm 3}
}
\affiliations{
    \textsuperscript{\rm 1}SKL-MAIS, Institute of Automation, Chinese Academy of Sciences\\
    \textsuperscript{\rm 2}School of Artificial Intelligence, University of Chinese Academy of Sciences\\
    \textsuperscript{\rm 3}Li Auto Inc.,
    \textsuperscript{\rm 4}Beijing University of Posts and Telecommunications\\
    \{chenshengqian2026, zhaozijie2022, wangen2026, yezhonghong2026, yuanheng.zhu, dongbin.zhao\}@ia.ac.cn,\\
    \{liujifan, wuguoxiong, wangchenfei, zhanyifei\}@lixiang.com,
    2023wangxiaoxu@bupt.edu.cn
}

\begin{document}

\maketitle

\begin{abstract}
Robust locomotion in challenging terrain requires proprioceptive feedback to track body motion and contact states during execution, together with visual perception, such as depth, to anticipate upcoming geometry before contact.
However, sensor noise, physical occlusion, and illumination-induced artifacts in real-world deployment can locally corrupt depth observations, thereby degrading locomotion performance and even causing unrecoverable failure states.
To address this challenge, we propose TrustLoco, a unified locomotion policy that uses trust-aware vision--proprioception fusion to remain robust under visual degradation. 
The Trust-Conditioned Fusion (TCF) module fuses proprioceptive observations with trusted visual observations within a unified actor policy, while the Visual Trust Estimator (VTE) module identifies and masks unreliable regions in the visual input.
A student-centric training scheme progressively transfers the unified policy from privileged geometric guidance to its deployable student interface within a single reinforcement-learning process.
We deploy the learned policy on a wheeled quadruped robot and test it in both laboratory and outdoor environments.
Across visual degradation levels, TrustLoco enables robust locomotion for climbing ($0.8$m, twice the standing height), leaping ($0.9$m, twice the body length), and traversing heterogeneous real world terrain.
Together, these results demonstrate the potential of TrustLoco as a practical solution for robust locomotion under visual degradation in challenging outdoor environments.
\end{abstract}

\begin{links}
    \link{Website}{https://shengqianchen.github.io/TrustLoco/}
    \link{Code}{https://github.com/ShengqianChen/TrustLoco}
\end{links}

\begin{figure}[!t]
\centering
\includegraphics[width=1.0\columnwidth]{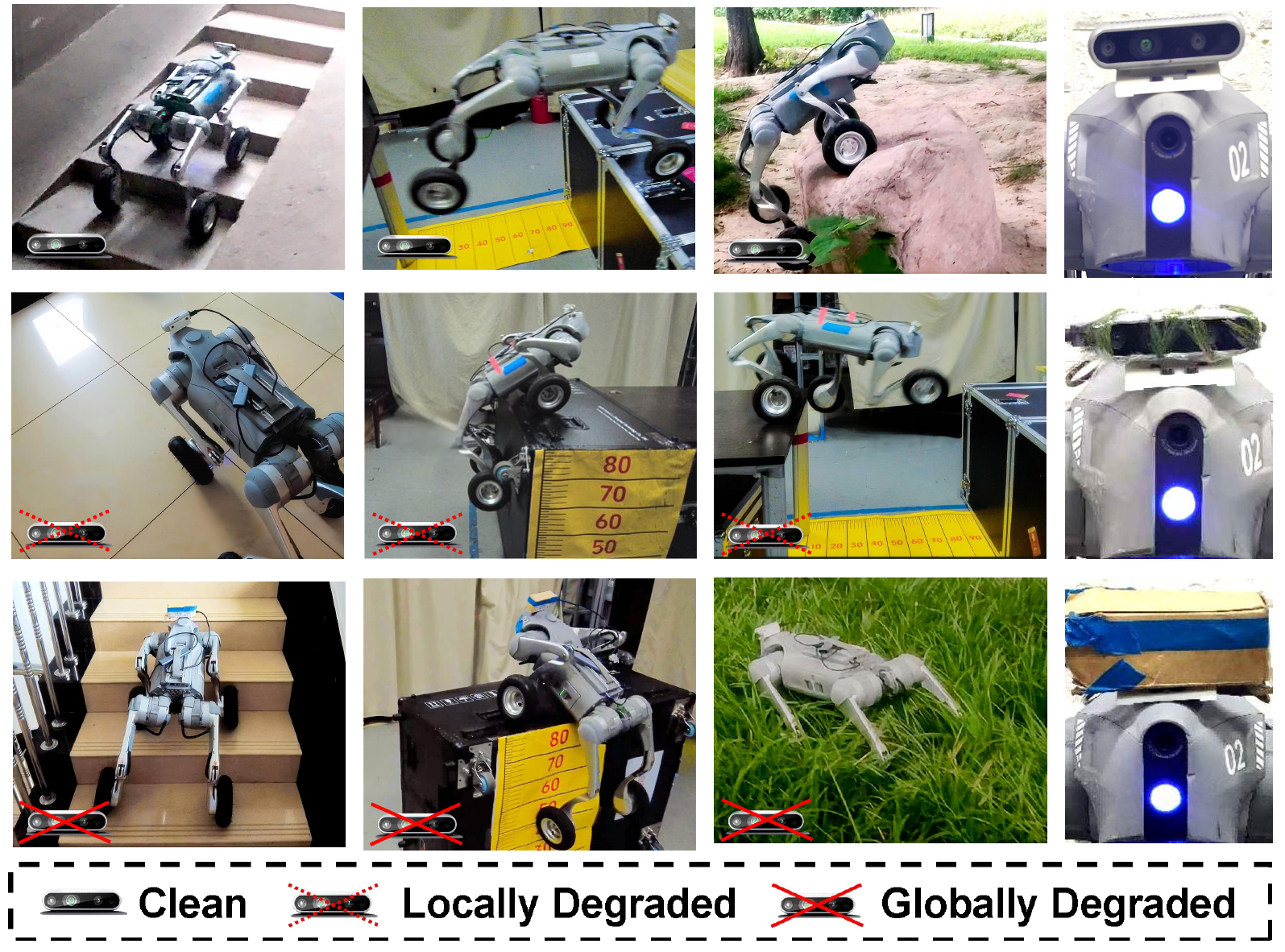}
\caption{Representative real-world \ours{} deployments in heterogeneous environments demonstrate robust, agile locomotion under clean, locally degraded, and globally degraded visual conditions.}
\label{fig:representative_deployments}
\end{figure}

\section{Introduction}

Robust quadrupedal locomotion over complex terrain requires timely information about terrain geometry and environmental dynamics to enable stable control \cite{hoeller2024anymal,kim2025highspeed}.
Traditional proprioceptive locomotion policies access this information through proprioception observations, using body motion, joint states, contacts, and previous actions to maintain control across diverse terrains and dynamics \cite{kumar2021rma,nahrendra2023dreamwaq}.
However, proprioception reveals terrain geometry only through its effects on contact and body motion.
Consequently, information about gaps, stair edges, and high platforms may arrive too late for the policy to prepare an appropriate traversal motion.

Vision provides a natural way to overcome this limitation by anticipating terrain before physical interaction.
Vision--proprioception policies can use this advance information to coordinate footholds and body motion, enabling agile locomotion and parkour behaviors beyond the capability of proprioceptive policies \cite{miki2022learning,cheng2023extreme}.
Their advantage, however, depends on the reliability of visual observations.
Outside controlled simulation, depth measurements can be corrupted by missing returns, occlusion, reflective or low-texture surfaces, near-field sensing gaps, motion blur, and calibration errors \cite{kong2023robodepth,zhu2025svdc,tong2025gs2dgs}.
Such corruption may produce an incorrect terrain estimate precisely when rapid contact coordination leaves little time for recovery.
Vision therefore extends the capability of proprioceptive locomotion, but treating it as uniformly trustworthy can compromise robustness under perceptual degradation.

Biological locomotion suggests that these sensory sources should not be treated as rigid, mutually exclusive modes. 
Human studies likewise show that visual and proprioceptive signals are integrated during motor planning \cite{vanbeers1999integration,sober2003multisensory} and dynamically reweighted as sensory conditions change \cite{asslander2014sensory}. 
Reliability-dependent cue weighting is also a broader principle of human multisensory and sensorimotor integration \cite{ernst2002humans,kording2004bayesian}.
The relevant principle is adaptation to sensory reliability: uncertain visual evidence should exert less influence, while dependable evidence should remain available to guide motion. 
For a robot, this raises a key question: \emph{can it fuse reliable vision with proprioception to enhance locomotion capability while maintaining robustness?}

To answer this question, we propose \ours{}, a unified policy for robust and agile quadrupedal locomotion under visual degradation.
\ours{} conditions vision--proprioception fusion on estimated visual reliability, retaining the ability to anticipate terrain while preventing corrupted observations from compromising control robustness.
Representative deployments under clean, locally degraded, and globally degraded visual conditions are shown in Figure~\ref{fig:representative_deployments}.
Our contributions are as follows:
\begin{enumerate}
    \item We propose \ours{}, a unified single-stage reinforcement-learning framework that enables robust and agile quadrupedal locomotion under visual degradation via trust-aware vision--proprioception fusion.
    \item We introduce a VTE--TCF design for trust-aware vision--proprioception fusion: 
 VTE produces a trust-masked depth frame and a patchwise visual reliability mask, which TCF uses to reweight retained visual and proprioceptive observations to construct a precise terrain representation for robust locomotion.
    \item We demonstrate in simulation and on hardware what is, to the best of our knowledge, the strongest reported robustness and agility combination for vision-guided quadrupedal parkour: a single unified policy demonstrates climbing ($0.8$~m, twice the standing height) and leaping ($0.9$~m, twice the body length) under clean and locally degraded conditions with up to $50\%$ corrupted depth, while retaining the same climbing capability under the globally degraded condition without usable visual input.
  \end{enumerate}

\section{Related Work}

\textbf{Proprioception-Based Locomotion.}
Proprioception-based policies use body-state feedback and action histories to achieve robust locomotion without exteroceptive sensing \cite{hwangbo2019learning,rudin2022learning}.
Analogous to in-context inference, temporal observations allow them to infer latent dynamics, terrain properties, and disturbances from recent body responses, as in RMA~\cite{kumar2021rma} and DreamWaQ~\cite{nahrendra2023dreamwaq}.
By conditioning actions on this recent context, the policy can adapt online to changes in terrain and dynamics without an explicit terrain model.
Imitation--relaxation, generative pre-training, adaptive internal representations, and world models further improve high-speed motion, behavior diversity, adaptation, and multi-robot coordination \cite{jin2022highspeed,han2024lifelike,long2024hybrid,margolis2022walk,zhao2026locowm,zhao2026seqwm,chai2025survey}.
However, terrain is inferred only after contact or body response, limiting traversal that requires anticipating gaps, platforms, or stairs \cite{nahrendra2023dreamwaq,hoeller2024anymal}.

\textbf{Vision-Guided Locomotion.}
Vision-guided policies address this limitation by combining depth, elevation maps, or local terrain scans with proprioception to anticipate upcoming geometry \cite{yang2021locotransformer,fu2022coupling,loquercio2023visual}.
This anticipation supports foothold placement and gait transitions on discontinuous terrain.
Such policies enable rough-terrain locomotion and parkour \cite{lee2020learning,miki2022learning,agarwal2023egocentric,zhuang2023parkour,cheng2023extreme}, while multi-skill and hierarchical systems extend these capabilities to more complex terrains \cite{hoeller2024anymal,kim2025highspeed,kang2026agile,zuo2026hmtf}.
Most approaches, however, fuse depth without explicitly modeling its reliability \cite{yang2021locotransformer,fu2022coupling,agarwal2023egocentric,zhuang2023parkour,cheng2023extreme}.
Real cameras face noise, occlusion, limited fields of view, failure, reflections, and unfamiliar geometry; the resulting visual degradation can turn local perception errors into irreversible control failures \cite{kong2023robodepth,ge2023metabev,hoeller2024anymal,zuo2026fom}.
Partial degradation is especially challenging because useful and misleading regions can coexist within the same frame.

\begin{figure*}[!t]
\centering
\includegraphics[width=1.0\textwidth]{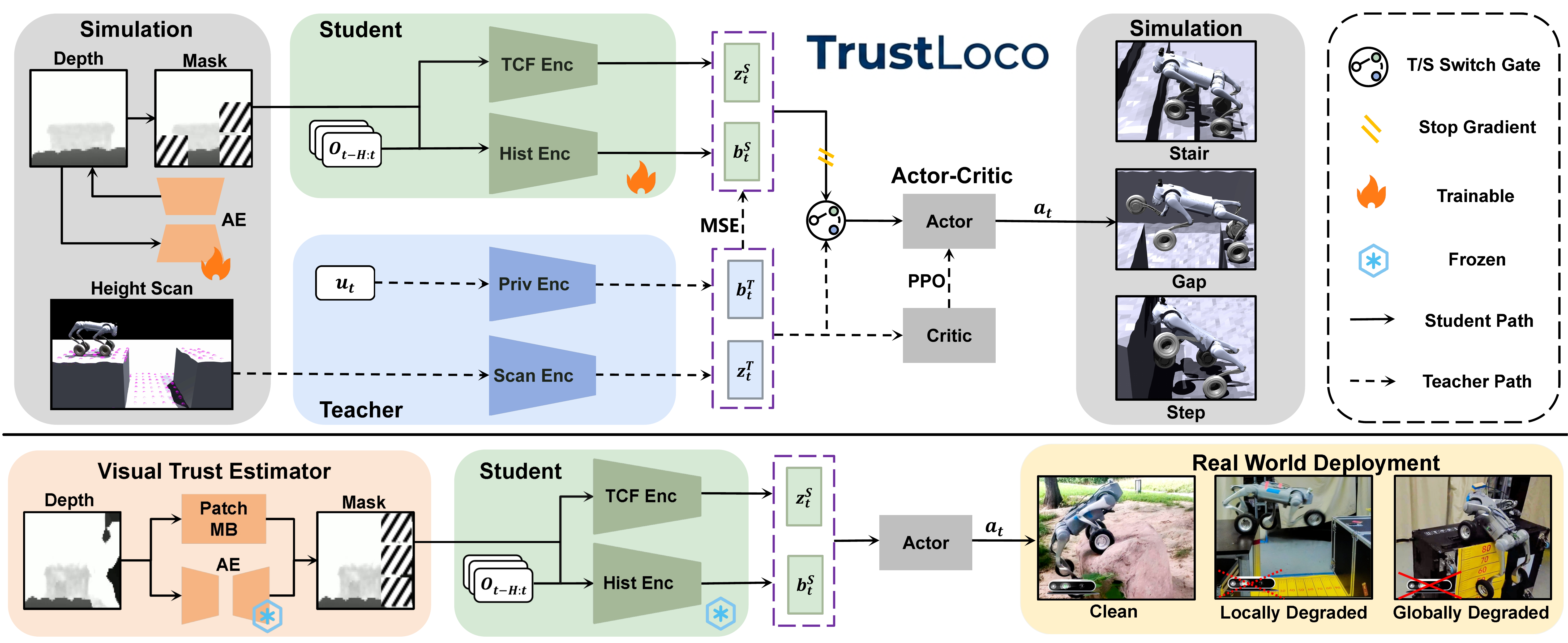}
\caption{TrustLoco architecture.
The teacher uses privileged height scans and environment factors, while the student uses trust-masked depth and proprioceptive history.
VTE checks local and global visual reliability; dashed paths are training-only.}
\label{fig:architecture}
\end{figure*}

\textbf{Locomotion under Visual Degradation.}
Recent work improves robustness to visual degradation through fallback control and robust multimodal modeling.
MBC~\cite{liu2024mbc} coordinates multiple policy branches, while RENet~\cite{zhang2025renet} switches between visual--proprioceptive and proprioceptive estimators when vision fails.
REAL~\cite{liu2026real} uses temporal memory and physics-guided filtering, whereas KiVi~\cite{li2025kivi} separates visual and proprioceptive pathways to preserve control under corrupted vision.
However, these methods handle visual degradation at the policy, estimator, or modality level without identifying which regions of a depth frame remain trustworthy.
Consequently, local corruption can contaminate the visual representation, while modality-level rejection discards still-valid terrain cues \cite{bao2025mint,ge2023metabev}.
Compared with these approaches, \ours{} uses VTE to estimate patchwise and frame-level depth trust and conditions TCF on these estimates to fuse trusted visual cues with proprioception within a unified policy.
This design preserves usable terrain preview under local corruption and progressively reduces reliance on vision as reliability deteriorates, falling back to proprioception under global failure without switching controllers.

\section{Method}

\subsection{Problem Formulation}

We model visually degraded locomotion as a partially observed Markov decision process $\mathcal{M}=(\mathcal{S},\mathcal{A},\mathcal{O},\mathcal{P},r)$ over a terrain distribution $\mathcal{T}$ and a visual-degradation distribution $\mathcal{G}$ \cite{ha2025learning,liu2025lfs}.
Here, $\mathcal{S}$, $\mathcal{A}$, and $\mathcal{O}$ are the state, action, and deployment observation spaces; $\mathcal{P}$ is the transition process; and $r$ is the per-step reward.
At step $t$, $\pi_\theta$ outputs an action $a_t\in\mathbb{R}^{16}$ for leg and wheel targets to maximize
\begin{equation}
\max_{\pi_\theta}\ \mathrm{E}_{\mathcal{T},\mathcal{G},\pi_\theta}\left[
\sum_{t=0}^{N}\gamma^t r_t\right].
\label{eq:locomotion_objective}
\end{equation}
Here, $N$ is the rollout horizon, $\gamma\in(0,1]$ is the discount factor, and $r_t$ combines forward and yaw command tracking with regularization for stable, hardware-feasible sim-to-real behavior.
Unlike conventional perceptive locomotion, the policy may encounter various visual degradation conditions during a rollout. 
The goal is therefore to learn a unified policy that uses reliable vision to anticipate terrain when available while retaining effective proprioceptive control otherwise.

\subsection{Method Overview}

\ours{} adopts a single-stage teacher--student architecture with an asymmetric actor--critic.
It uses two latent factors to represent the surrounding terrain and adaptation-relevant dynamics for sim-to-real transfer, respectively.
The teacher pathway utilizes privileged information available in simulation, whereas the student pathway performs inference using only observations available at deployment.
Figure~\ref{fig:architecture} summarizes this training-time scaffold and its deployable pathway.


\paragraph{Unified policy interface.}
At each step, $\pi_\theta$ receives proprioceptive state $o_t\in\mathbb{R}^{57}$ (angular velocity, orientation, commands, joint states, previous action), terrain latent $z_t^\ell$, and adaptation context latent $b_t^\ell$.
The interface index $\ell\in\{T,S\}$ selects teacher latents during privileged rollouts and student latents for deployable observations:
\begin{equation}
a_t\sim\pi_\theta\!\left(a_t\mid o_t,z_t^\ell,b_t^\ell\right),
\qquad \ell\in\{T,S\}.
\label{eq:unified_actor}
\end{equation}
\paragraph{Teacher pathway.}
The training-only teacher comprises a privileged encoder and a scan encoder.
The privileged encoder takes simulation environment factors $u_t$---including mass, friction, motor strength, and contact information---and encodes them into $b_t^T$.
The scan encoder takes the privileged local height map $s_t^{\mathrm{scan}}$ and encodes upcoming terrain geometry into $z_t^T$.

\paragraph{Student pathway.}
The deployable student comprises a history encoder (Hist Enc) and a Trust-Conditioned Fusion module (TCF).
Hist Enc takes the $H$-step proprioceptive history $h_t=[o_{t-H+1},\dots,o_t]$ and produces $b_t^S$.
Before visual features enter the TCF encoder, the VTE module filters the raw depth frame $d_t$, producing a trust-masked frame $d_t^m$ and patchwise mask $m_t$. 
The TCF encoder combines $(d_t^m,m_t)$ with the proprioceptive history $h_t$ to produce the terrain latent $z_t^S$. 

\paragraph{Asymmetric critic.}
The training-only value function $V_\phi$, with parameters $\phi$, receives the full privileged state,
\begin{equation}
V_\phi(s_t),\qquad
s_t=[o_t,s_t^{\mathrm{scan}},u_t,h_t].
\label{eq:privileged_critic}
\end{equation}
Privileged information enables the critic to better guide actor optimization.

\subsection{Visual Trust Estimator Module}

The key question is not simply whether to use vision, but which visual regions remain trustworthy. In locally degraded frames, accepting the full image exposes the policy to corrupted geometry, whereas a $0/1$ frame-level switch discards intact visual cues needed to anticipate terrain; in globally degraded frames, no reliable visual cue remains and the policy must rely on proprioception.

Patch-level anomaly detection has supported localized defect inspection in industrial imagery and deviation identification in medical images \cite{yi2020patch,roth2022total,batzner2024efficient,baur2021autoencoders}. 
Motivated by this capability, \ours{} designs a Visual Trust Estimator module (VTE), a two-level visual reliability mechanism: a Patch Memory Bank (Patch MB) identifies locally anomalous depth patches, while AE reconstruction assesses whole-frame reliability.
Throughout this work, visual \emph{trust} denotes a patchwise binary decision to accept or reject depth regions based on anomaly detection.
The VTE module $\mathcal{R}$ converts the input depth frame $d_t$ into a trust-aware representation,
\begin{equation}
(d_t^m,m_t)=\mathcal{R}(d_t),
\label{eq:vte_masking}
\end{equation}
by partitioning the frame into $P$ patches, where $m_t\in\{0,1\}^{P}$ is the patchwise trust mask and $d_t^m$ retains the accepted regions: $(m_t)_p=1$ accepts patch $p$ as trusted, whereas $(m_t)_p=0$ rejects it. This representation isolates local failures while retaining reliable visual cues for terrain anticipation.

During training, VTE learns a CNN depth autoencoder $A_{\mathrm{AE}}=D_{\mathrm{AE}}\circ E_{\mathrm{AE}}$ from depth rollouts, with encoder $E_{\mathrm{AE}}$ and decoder $D_{\mathrm{AE}}$.
The trained encoder provides patch features $F_{\mathrm{MB}}(d_t)_p=E_{\mathrm{AE}}(d_t)_p$.
For each patch $p$, $\mathcal{B}_p$ contains clean features only from that patch, sampled uniformly across terrain families and difficulty levels; the complete Patch MB is $\mathcal{B}=\{\mathcal{B}_p\}_{p=1}^{P}$.
For patch $p$, the nearest-neighbor Patch MB score and its local trust decision are
\begin{equation}
\begin{aligned}
\delta_{t,p}^{\mathrm{MB}}&=\min_{v\in\mathcal{B}_p}\left\|F_{\mathrm{MB}}(d_t)_p-v\right\|_2,\\
(m_t)_p&=\mathbb{I}\left[\delta_{t,p}^{\mathrm{MB}}\leq\tau_p^{\mathrm{MB}}\right],
\end{aligned}
\label{eq:patch_mb_trust}
\end{equation}
where $\tau_p^{\mathrm{MB}}$ is the per-patch threshold calibrated on clean rollouts and $\mathbb{I}[\cdot]$ is the indicator function.
This patchwise check preserves reliable regions under local degradation.

The second level of the VTE module is an AE reconstruction check for whole-frame reliability.
For an input depth frame $d_t$, the trained autoencoder produces $\widehat d_t=A_{\mathrm{AE}}(d_t)$.
Its reconstruction MSE and gradient MSE thresholds are therefore set to the corresponding mean errors measured from real-robot frames with a fully occluded camera, whose point clouds are entirely spurious.
Exceeding either threshold masks the entire frame, preventing globally corrupted inputs from passing the local Patch MB check because a few patches receive low anomaly scores.

Policy training does not depend on online decisions by the VTE module.
Instead, a mask curriculum randomly masks none, some, or all of the visual patches at the TCF input (clean, locally degraded, and globally degraded conditions) to simulate VTE rejection, without exposing the policy to test-time depth corruptions.
The student thus learns the common interface $(d_t^m,m_t)$ across visual conditions rather than relying on a single ideal camera condition.

\subsection{Trust-Conditioned Fusion Module}

The student encodes the trust-masked depth frame into patchwise visual features and summarizes recent proprioception into a compact set of motion features.
Inspired by attention-based map encoding that conditions terrain feature selection on proprioception \cite{he2025attention}, we construct the Trust-Conditioned Fusion Module (TCF module) to combine these two modalities.

The depth and history encoders $E_D$ and $E_H$ map trust-masked depth $d_t^m$ and proprioceptive history $h_t$ to visual patch features $V_t=E_D(d_t^m,m_t)$ and proprioceptive features $P_t=E_H(h_t)$, respectively.

The query encodes motion context and visual trust,
\begin{equation}
q_t=f_q\!\left(P_t,m_t\right),
\label{eq:tfc_query}
\end{equation}
to represent the current robot state and visual trust condition.
With $X_t=[V_t,P_t]$ ($P$ visual, $K$ proprioceptive tokens) and $\tilde{m}_t=[m_t,\mathbf{1}_K]$ leaving proprioception unmasked,
\begin{equation}
z_t^S=f_z\!\left(\operatorname{GRU}\!\left(
\operatorname{MHA}(q_t,X_t,X_t;\tilde{m}_t),\,g_{t-1}\right)\right).
\label{eq:tfc_fusion}
\end{equation}
Here, $[\,,\,]$ is concatenation; $f_q,f_z$ are projections; MHA is multi-head attention \cite{vaswani2017attention}; and $g_{t-1}$ is the prior gated recurrent unit (GRU) hidden state.
The attention reweights visual and proprioceptive tokens according to the trust mask: trusted patches support obstacle anticipation, corrupted regions cannot dominate the terrain latent, and when no visual patch is trusted, it attends only to proprioceptive features.
Proprioceptive locomotion is therefore a limiting case of fusion rather than a separate policy branch.

\subsection{Student-Centric Teacher--Student Training}                                                                                                                                                                         

The training-only teacher encoders use privileged simulation signals to guide student encoders that use deployable observations. 
Given that height-scan and degraded vision--proprioception representations differ substantially in fidelity, Student-Centric Teacher--Student (SC-TS) training evaluates the depth student in all environments while scheduling the actor interface from scan to student latents.

SC-TS begins with actor rollouts using scan latents while the student learns teacher latents through truncated backpropagation through time in all environments, enabling rapid terrain exploration and a useful geometric representation. The student interface fraction then increases to one and the scan encoder is frozen as a geometric target, progressively adapting the actor to student latents without requiring the two representations to be identical.

\newcommand{\RobustnessAndHardwareFigure}{%
\begin{figure*}[!t]
\centering
\small
\setlength{\tabcolsep}{0pt}
\begin{tabular*}{\textwidth}{@{\extracolsep{\fill}}llcccccccc@{}}
\toprule
 & & \multicolumn{4}{c}{Ours \& Ablations} & \multicolumn{4}{c}{Baselines} \\
\cmidrule(lr){3-6}\cmidrule(lr){7-10}
Corruption & Level & \textsc{TrustLoco} & w/o VTE & w/o TCF & $0/1$ Sw. & EP & RENet & KiVi & REAL \\
\midrule
\multirow{3}{*}{Artifact}
  & L1 & \scorepair{\mathbf{99.4}}{87.1} & \scorepair{\mathbf{99.4}}{87.1} & \scorepair{95.3}{\mathbf{90.1}} & \scorepair{72.9}{45.0} & \scorepair{77.9}{46.3} & \scorepair{92.5}{79.7} & \scorepair{95.0}{81.2} & \scorepair{92.6}{66.3} \\
  & L2 & \scorepair{\mathbf{99.3}}{\mathbf{87.1}} & \scorepair{97.0}{77.9} & \scorepair{86.5}{71.9} & \scorepair{67.3}{38.8} & \scorepair{75.7}{40.0} & \scorepair{91.2}{77.5} & \scorepair{95.5}{83.5} & \scorepair{91.4}{63.7} \\
  & L3 & \scorepair{\mathbf{98.3}}{\mathbf{85.5}} & \scorepair{92.1}{58.6} & \scorepair{82.0}{66.3} & \scorepair{58.4}{34.3} & \scorepair{69.6}{28.7} & \scorepair{87.8}{65.6} & \scorepair{91.2}{59.6} & \scorepair{90.8}{58.6} \\
\midrule
\multirow{3}{*}{Sky}
  & L1 & \scorepair{\mathbf{99.5}}{\mathbf{93.2}} & \scorepair{99.4}{84.2} & \scorepair{96.4}{87.5} & \scorepair{83.1}{62.6} & \scorepair{76.0}{43.1} & \scorepair{92.6}{79.7} & \scorepair{95.0}{81.1} & \scorepair{92.1}{64.6} \\
  & L2 & \scorepair{99.2}{\mathbf{88.9}} & \scorepair{\mathbf{99.3}}{83.0} & \scorepair{94.8}{86.2} & \scorepair{75.4}{56.5} & \scorepair{77.2}{44.7} & \scorepair{92.7}{80.9} & \scorepair{94.6}{80.9} & \scorepair{92.2}{65.5} \\
  & L3 & \scorepair{\mathbf{99.7}}{\mathbf{96.9}} & \scorepair{98.4}{82.5} & \scorepair{90.5}{71.9} & \scorepair{61.3}{40.5} & \scorepair{69.2}{39.4} & \scorepair{90.1}{75.7} & \scorepair{94.5}{79.8} & \scorepair{92.5}{67.6} \\
\midrule
\multirow{3}{*}{Gaussian}
  & L1 & \scorepair{\mathbf{99.1}}{\mathbf{94.0}} & \scorepair{\mathbf{99.1}}{78.7} & \scorepair{97.3}{83.6} & \scorepair{96.5}{67.8} & \scorepair{71.1}{41.0} & \scorepair{91.7}{78.3} & \scorepair{96.0}{84.0} & \scorepair{91.8}{64.8} \\
  & L2 & \scorepair{\mathbf{98.3}}{\mathbf{92.0}} & \scorepair{98.0}{72.9} & \scorepair{95.9}{66.6} & \scorepair{60.7}{30.2} & \scorepair{63.2}{26.5} & \scorepair{92.6}{80.5} & \scorepair{95.4}{82.7} & \scorepair{91.4}{63.9} \\
  & L3 & \scorepair{\mathbf{93.8}}{\mathbf{77.6}} & \scorepair{89.3}{60.4} & \scorepair{93.4}{63.5} & \scorepair{56.8}{28.4} & \scorepair{50.6}{0.2} & \scorepair{91.7}{68.5} & \scorepair{92.3}{54.7} & \scorepair{91.6}{62.6} \\
\midrule
\multirow{3}{*}{Combined}
  & L1 & \scorepair{\mathbf{98.6}}{\mathbf{87.9}} & \scorepair{97.7}{73.1} & \scorepair{93.8}{82.3} & \scorepair{58.5}{33.7} & \scorepair{59.4}{20.9} & \scorepair{89.1}{71.2} & \scorepair{94.0}{81.9} & \scorepair{91.9}{62.2} \\
  & L2 & \scorepair{\mathbf{90.6}}{\mathbf{72.7}} & \scorepair{90.3}{52.9} & \scorepair{87.6}{72.1} & \scorepair{58.2}{34.3} & \scorepair{55.4}{10.6} & \scorepair{84.5}{54.2} & \scorepair{89.6}{53.5} & \scorepair{80.0}{44.0} \\
  & L3 & \scorepair{\mathbf{74.9}}{\mathbf{66.5}} & \scorepair{74.1}{43.8} & \scorepair{74.6}{59.4} & \scorepair{57.6}{29.0} & \scorepair{50.8}{3.3} & \scorepair{61.2}{33.8} & \scorepair{66.8}{49.6} & \scorepair{66.7}{41.1} \\
\bottomrule
\end{tabular*}
\captionof{table}{Simulated depth corruptions (MXD/Success, \%; EP: Extreme Parkour, $0/1$ Sw.: $0/1$ Switch; best in bold).}
\label{tab:depth_corruption}
\includegraphics[width=1.0\textwidth]{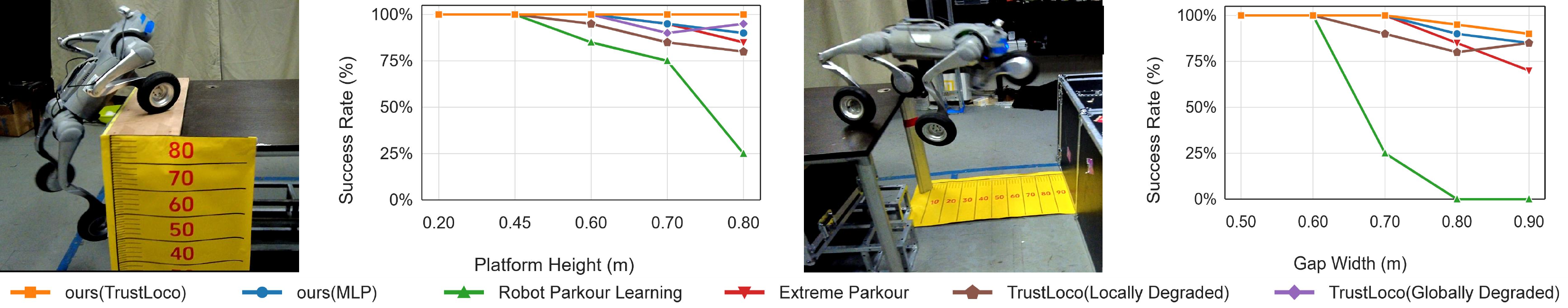}
\captionof{figure}{Real-world platform ($0.20$--$0.80$~m) and gap ($0.50$--$0.90$~m) success rates averaged over 20 trials.}
\label{fig:real_extreme_obstacles}
\end{figure*}
}

\newcommand{\HardwareVisualizationFigure}{%
\begin{figure*}[t]
\centering
\includegraphics[width=1.0\textwidth]{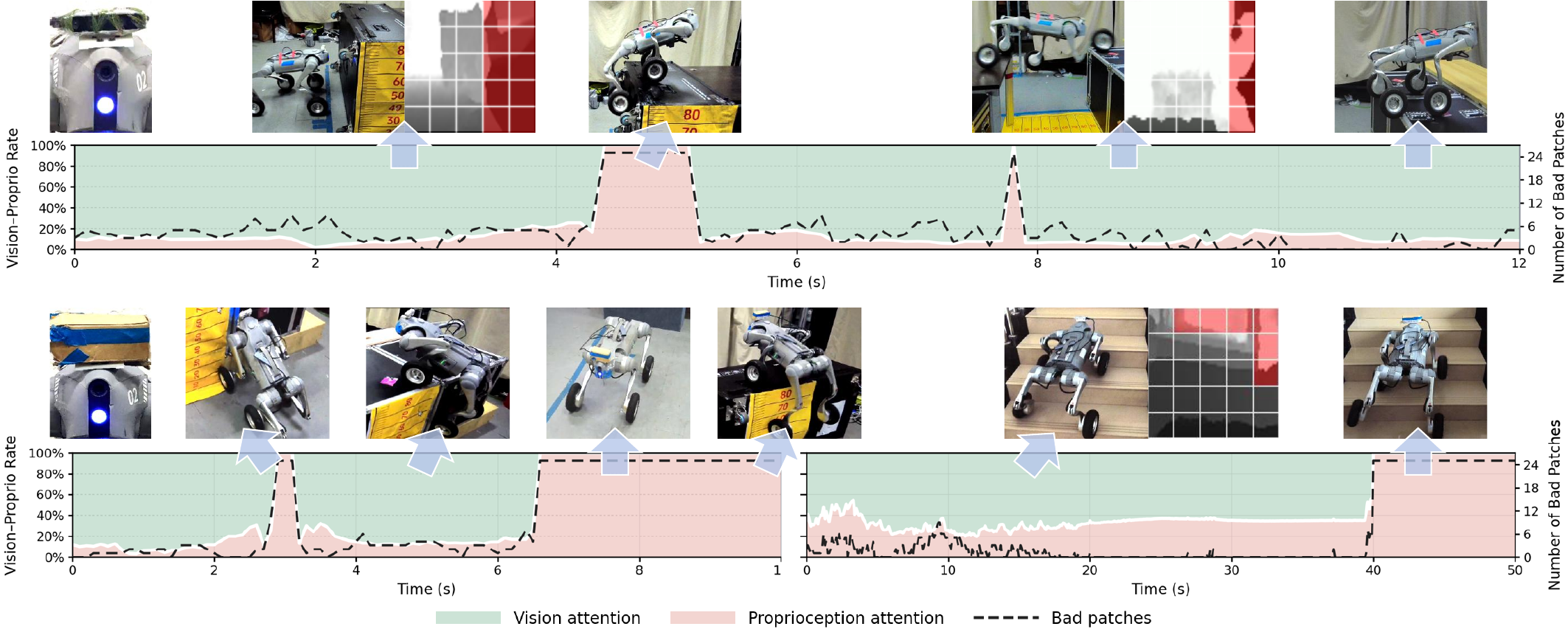}
\caption{Real-world responses to local and global depth degradation.
Robot snapshots and VTE patch masks are aligned with the number of rejected patches and the TCF attention assigned to vision and proprioception.
As visual reliability decreases, VTE rejects corrupted regions and TCF shifts attention toward proprioception.}
\label{fig:hardware_visualization}
\end{figure*}
}

For each rollout, PPO \cite{schulman2017proximal} optimizes the actor--critic on the scheduled teacher or student interface.
In parallel, the student learns the teacher's terrain and context representations by minimizing
\begin{equation}
\mathcal{L}_{\mathrm{distill}}
=\|z_t^S-\mathrm{sg}(z_t^T)\|_2^2
+\|b_t^S-\mathrm{sg}(b_t^T)\|_2^2,
\label{eq:student_supervision}
\end{equation}
where $\mathrm{sg}(\cdot)$ stops gradients through the target. The VTE autoencoder is optimized separately from depth rollouts.

\newcommand{\OutdoorRouteFloat}{%
\begin{figure*}[!t]
\centering
\includegraphics[width=0.85\textwidth]{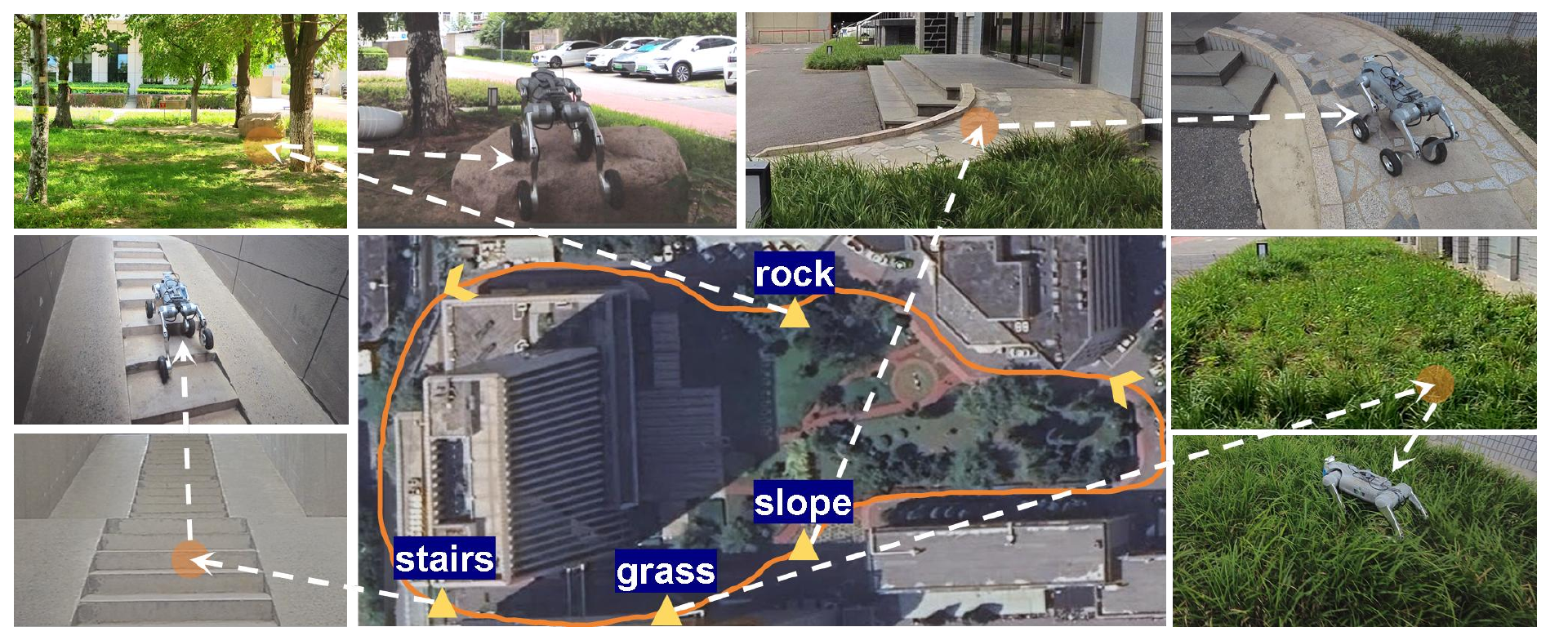}
\caption{Outdoor $500$~m deployment across grass, a $0.65$~m rock, wet soil, pavement, and stairs under changing illumination.}
\label{fig:outdoor_route}
\end{figure*}
}

\begin{table*}[!t]
\centering
\small
\setlength{\tabcolsep}{2pt}
\begin{tabular*}{\textwidth}{@{\extracolsep{\fill}}lcccc!{\vrule width 0.5pt}cc@{}}
\toprule
Terrain & \textsc{TrustLoco} & Oracle & CTS & Extreme Parkour & \textsc{TrustLoco} (GD) & DreamWaQ \\
\midrule
Gap & \scorepair{\mathbf{99.8\pm3.1}}{\underline{98.9}} & \scorepair{\mathbf{99.8\pm1.1}}{\mathbf{99.6}} & \scorepair{86.3\pm17.5}{89.8} & \scorepair{\underline{94.0\pm23.9}}{90.5} & \scorepair{12.4\pm0.0}{0.0} & \scorepair{12.4\pm0.0}{0.0} \\
Step & \scorepair{\underline{99.7\pm1.5}}{\underline{99.4}} & \scorepair{\mathbf{99.9\pm0.7}}{\mathbf{99.8}} & \scorepair{99.3\pm2.3}{94.9} & \scorepair{90.4\pm11.6}{94.5} & \scorepair{99.4\pm7.6}{99.3} & \scorepair{33.5\pm13.1}{0.0} \\
Staircase & \scorepair{\underline{99.5\pm1.9}}{92.4} & \scorepair{\mathbf{99.9\pm1.4}}{\mathbf{99.9}} & \scorepair{86.2\pm12.8}{72.4} & \scorepair{86.5\pm10.5}{22.4} & \scorepair{98.4\pm1.6}{\underline{98.0}} & \scorepair{88.1\pm32.4}{88.1} \\
\bottomrule
\end{tabular*}
\caption{Performance on progressive obstacle courses (MXD / Success, \%).
The vertical separator divides settings with and without visual/privileged terrain anticipation: \ours{} (GD) denotes globally degraded \ours{} with all depth patches masked, whereas DreamWaQ is proprioception-only.
Best and second-best results are bold and underlined.}
\label{tab:sim_benchmark}
\end{table*}

\section{Experiments}

To answer the question posed in the Introduction---whether a locomotion policy can fuse reliable visual evidence with proprioception to improve capability without sacrificing robustness---we evaluate (i) overall obstacle-traversal performance compared with open-source baselines (Table~\ref{tab:sim_benchmark}), (ii) robustness to structured depth corruption through VTE and TCF ablations (Figure~\ref{fig:depth_corruption}; Table~\ref{tab:depth_corruption}), and (iii) indoor and outdoor hardware performance under obstacle and occlusion conditions (Figures~\ref{fig:real_extreme_obstacles}--\ref{fig:outdoor_route}).

\paragraph{Experimental setup.}
We train \ours{} in Isaac Gym with 4,096 parallel environments on flat, platform, gap, and staircase terrains sampled by a progressive curriculum. The actor runs at 50~Hz, while depth acquisition, VTE, and TCF run at 10~Hz. We deploy on a Unitree Go2-W robot ($0.40$~m standing height; $0.45$~m body length) using an onboard NVIDIA Jetson Orin NX.

\subsection{Simulation Experiments}

\paragraph{Analysis of comparison.}
We evaluate parkour capability and corruption robustness using Mean X-Displacement (MXD, normalized forward distance) and success (course completion rate).

\begin{itemize}
    \item Oracle: the unified policy receives the encoded privileged latents $(z_t^T,b_t^T)$ as input in simulation.
    \item \ours{} (globally degraded): the unified policy is evaluated after all depth patches are masked, measuring the proprioceptive fallback.
    \item w/o VTE: the VTE module is removed, so the degraded depth observation is passed directly to the fusion pathway without trust masking.
    \item w/o TCF: the TCF module is replaced with a simple MLP fusion module.
    \item $0/1$ Switch: visual input is controlled by a binary frame-level switch instead of patchwise reliability estimation.
    Following RENet~\cite{zhang2025renet}, the switch threshold is the largest reconstruction difference observed on clean training depth, rather than the threshold obtained by calibrating the VTE module on real occlusions.
    \item DreamWaQ~\cite{nahrendra2023dreamwaq}: a proprioception baseline that infers terrain information from passive contacts.
    \item CTS~\cite{wang2024cts}: a single-stage concurrent teacher--student learning baseline in which equal numbers of environments use teacher and student latents throughout training.
    \item Extreme Parkour~\cite{cheng2023extreme}: a vision-based parkour baseline for challenging obstacle traversal.
    \item RENet~\cite{zhang2025renet}, KiVi~\cite{li2025kivi}, REAL~\cite{liu2026real}: degraded-vision baselines.
\end{itemize}

\paragraph{Progressive obstacle-course evaluation.}
For each terrain category (gap, step, and staircase), we form a course by arranging ten obstacles of the same type in order of increasing difficulty.  
The courses include gaps up to $0.90$~m, steps up to $0.80$~m, and staircase risers up to $0.20$~m.  
We evaluate 512 rollouts per terrain type under a $1$~m/s forward command.  
All methods are evaluated under this common protocol. 

Table~\ref{tab:sim_benchmark} shows that \ours{} approaches the privileged Oracle while outperforming the visual parkour baselines across all three courses.  
CTS and Extreme Parkour suffer from privileged-to-deployable gaps: CTS requires one actor to accommodate mismatched teacher and student latent distributions, whereas Extreme Parkour transfers a privileged policy to deployable visual observations through two-stage distillation.  
In contrast, SC-TS bridges this gap by training the student in every environment while progressively shifting the actor from privileged to deployable latents.  
The resulting single-stage framework improves cross-terrain generalization and completion over the compared concurrent and two-stage baselines.
With all depth patches masked, \ours{} outperforms the proprioception-only DreamWaQ overall, particularly on steps and staircases, demonstrating the strong proprioceptive fallback retained by the unified policy.  
Both methods without visual anticipation fail on gaps, further showing that reliable terrain anticipation is essential for takeoff decisions.
Together, these results show that \ours{} preserves both anticipatory visual capability and strong proprioceptive fallback.

\paragraph{Structured vision corruption tests.}
\begin{figure}[!t]
\centering
\includegraphics[width=\columnwidth]{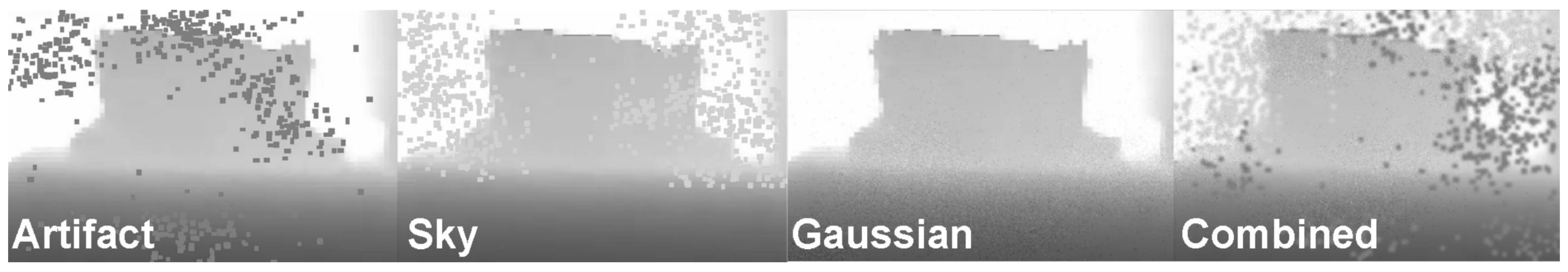}
\caption{Synthetic depth-corruption patterns: Artifact, Sky, Gaussian, and Combined.}
\label{fig:depth_corruption}
\end{figure}
\RobustnessAndHardwareFigure
\HardwareVisualizationFigure
\OutdoorRouteFloat
Figure~\ref{fig:depth_corruption} illustrates three individual depth corruptions (Artifact, Sky, and Gaussian), together with a compound condition that combines them with additional Contour and Blur perturbations. 
Table~\ref{tab:depth_corruption} compares \ours{} against ablation and baseline methods.

Across the four corruption families, \ours{} achieves the strongest overall performance. 
The VTE and TCF ablations remain relatively close under mild corruption, but their gaps to \ours{} widen at higher severity. 
Under severe Combined corruption, \ours{} and its two ablations achieve similar average progress, yet \ours{} maintains a higher completion rate, indicating more robust traversal when valid depth evidence is scarce.

The ablations show that VTE and TCF play complementary roles. 
Without VTE, corrupted patches enter the terrain representation; the resulting high progress but lower completion is consistent with failures occurring later in the course. 
Without TCF, the policy lacks an explicit mechanism for conditioning fusion on visual reliability, so masking alone becomes insufficient at high severity. 
The $0/1$ Switch performs poorly under severe corruption.
Among the baselines, Extreme Parkour lacks reliability handling and degrades sharply; RENet, KiVi, and REAL outperform Extreme Parkour under mild corruption, but their success rates decline substantially under severe corruption. 
Overall, these results validate the trust-aware VTE--TCF mechanism, showing that local reliability estimation and trust-conditioned vision--proprioception fusion improve locomotion robustness under diverse depth degradations.

\subsection{Real-World Experiments}

\paragraph{Obstacle trials under clean visual conditions.}
Figure~\ref{fig:real_extreme_obstacles} evaluates physical parkour on the Unitree Go2-W across progressively higher platforms and wider gaps, with 20 independent trials per condition.
\ours{} maintains the strongest success rates as difficulty increases and remains robust at the most challenging settings, demonstrating agile locomotion under clean visual conditions.
It consistently outperforms Robot Parkour Learning~\cite{zhuang2023parkour} and Extreme Parkour~\cite{cheng2023extreme}, particularly on high platforms and wide gaps.
This improvement is attributed to our SC-TS framework, which avoids performance degradation seen in two-stage algorithms.

\paragraph{Visual trials with local and global degradation.}
We construct local degradation from representative deployment failures by moving foliage across the camera view so that up to the right half of the point cloud becomes invalid, and by inducing reflection artifacts from tiled and glass surfaces during stair traversal.
Close-range depth failures near high platforms provide an additional severe case that triggers full-frame rejection, while global degradation is produced by fully enclosing the depth camera with a box.
Figure~\ref{fig:real_extreme_obstacles} shows that performance declines only modestly from the clean condition on the locally degraded platform and gap trials, while \ours{} retains strong high-platform performance under global degradation.
Figure~\ref{fig:hardware_visualization} further shows stair traversal through proprioceptive fallback and explains these behaviors through the VTE--TCF response.
VTE removes implausible local patches under foliage occlusion and surface reflections, switches to a full-frame mask when close-range corruption becomes sufficiently severe, and rejects all visual input under box occlusion.
TCF shifts attention from vision to proprioception as reliability drops, falling back to proprioception when no patch is trusted.

\paragraph{Long-Horizon Outdoor Deployment.}
Figure~\ref{fig:outdoor_route} shows an approximately $500$~m, $12$-minute outdoor deployment.
Without retraining, the same policy traverses an irregularly shaped $0.65$~m rock and handles tall-grass occlusion, wet soil, rubberized pavement, stairs, and changing illumination, all outside the training curriculum.
Completing this heterogeneous route without manual controller switching demonstrates sustained agile locomotion and zero-shot generalization to complex outdoor conditions.

\section{Conclusions and Limitations}

In this work, we present \ours{}, a unified single-policy framework for vision-guided parkour under degraded depth observations. 
By coupling the VTE module with the TCF module, \ours{} uses trusted depth regions to anticipate terrain in the locally degraded condition and falls back on proprioception in the globally degraded condition. 
Its student-centric training scheme transfers privileged geometric guidance to a deployable interface, enabling agile traversal of $0.80$~m platforms under clean, locally degraded, and globally degraded conditions and $0.90$~m gaps under clean and locally degraded conditions, as well as a $500$~m outdoor deployment. 
Simulation and real-world experiments demonstrate that TrustLoco preserves robust and agile locomotion under visual degradation.

Future work will extend this robustness beyond the evaluated synthetic corruptions and physical occlusions to semantically complex scenes, broader sensor faults, and more diverse outdoor terrains.

\section*{Acknowledgments}
This work was supported in part by the National Natural Science Foundation of China under Grants 62293541 and 62136008, and in part by the Beijing Nova Program under Grant 20240484514.

\bibliography{references}

\end{document}